%% file: root.tex
\documentclass[letterpaper,10pt,conference]{ieeeconf}

\IEEEoverridecommandlockouts
\usepackage[T1]{fontenc}
\usepackage{times}
\usepackage{amsmath}
\usepackage{amssymb}
\usepackage{graphicx}
\usepackage{booktabs}
\usepackage{array}
\usepackage{multirow}
\usepackage{cite}
\usepackage{url}
\usepackage{xcolor}
\usepackage{capt-of}

\renewcommand\footnoterule{\kern-3pt \hrule width 0.4\columnwidth height 0.4pt \kern 2.6pt}

\title{\LARGE \bf
AVeG: Agentic Generation of Verifiable and Task-Aware\\
Simulation Environments for Embodied AI
}

\author{%
Rongkang Chen$^{1,2}$\quad
Yuchen Kang$^{1}$\quad
Lei Yi$^{1,\dagger}$\\[4pt]
{\normalfont\normalsize $^{1}$XPENG Robotics \qquad $^{2}$Peking University}%
\thanks{$^{\dagger}$Corresponding author.}%
}

\IEEEaftertitletext{%
\vspace{-12pt}%
\begin{center}%
    \includegraphics[width=\textwidth]{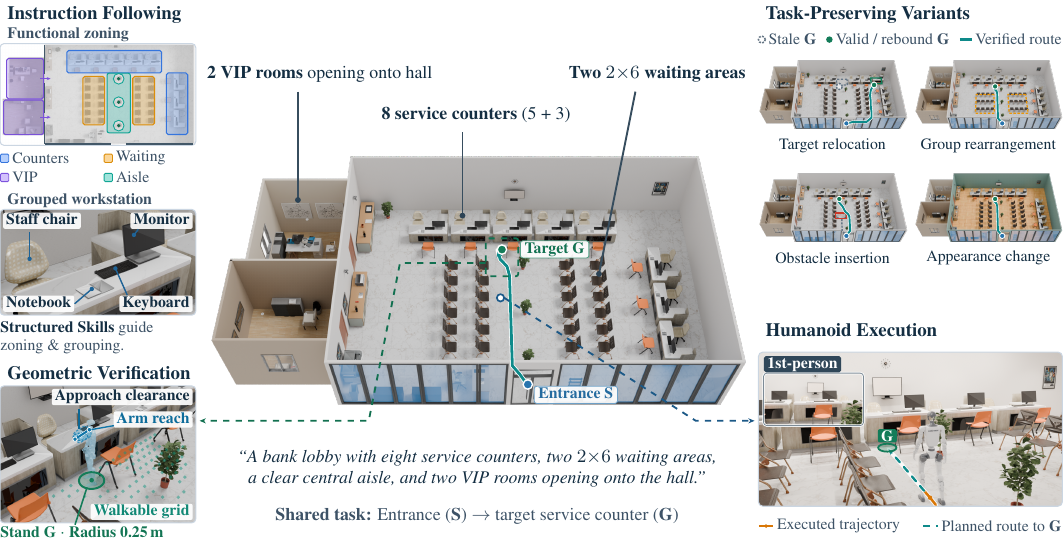}\\[-4pt]%
    \captionof{figure}{\textbf{Verifiable, task-aware environment generation with AVeG.} Centered on an illustrative three-room public bank, AVeG organizes multi-zone spatial structure, room openings, and Skill-guided workstation groups (\emph{top left}), verifies 0.25\,m-radius walkable geometry, stand pose \textbf{G}, URDF arm reach, and shoulder-to-target approach clearance (\emph{bottom left}), preserves shared navigation feasibility across target relocation, group rearrangement, obstacle insertion, and appearance variation via automatic rebinding and route re-validation (\emph{top right}), and supports downstream simulated Unitree G1 navigation to the verified target (\emph{bottom right}).}%
    \label{fig:teaser}%
\end{center}%
\vspace{4pt}%
}

\begin{document}
\bstctlcite{AVeG:BSTcontrol}

\maketitle
\thispagestyle{empty}
\pagestyle{empty}

\begin{abstract}
3D simulation environments are essential infrastructure for embodied AI, where rapid iteration demands generating environments at scale. Yet expanding coverage across diverse inputs, multi-room layouts, and long-tail domains often breaks prompt fidelity, functional organization, or task feasibility. We present AVeG, an agentic framework for verifiable and task-aware environment generation whose quality and feasibility judgments rest on explicit criteria, recorded check results, and traceable evidence. Its stage-aware generator extracts traceable requirements and reference visual cues into a Functional Scene Program, guiding decisions across eight construction hooks while layouts remain adjustable, from single rooms to multi-story buildings. Building on this generator, scene families vary layout, object, appearance, and difficulty factors under shared task invariants, rebinding and revalidating every variant. A generator-independent evaluator integrates geometric rules, multi-view visual-semantic assessment, and task-geometry checks for AVeG and external scenes, while a semi-automatic Miner converts recurring findings into human-reviewed Scene Skills. Across 28 ordinary and long-tail prompts, AVeG without Skills surpasses adapted SAGE and SceneSmith baselines on all three layers; on nine held-out prompts in three specialized domains, structured Skills exceed delayed textual guidance by 32.6 visual-semantic points. The evaluator detects 39/45 controlled defects and reaches 84.0\% pairwise agreement with human majority preferences. Across 72 family members (6 bases, 66 variants), rebinding lifts valid bindings from 53/66 to 66/66 variants; on the 39 seat-approach scenes, simulated G1 navigation success declines monotonically with planned difficulty (73.8\% to 38.5\% under local navigation; 35.4\% to 7.7\% under walking and turning).
\end{abstract}

\input{sections/01_introduction}
\input{sections/03_method}
\input{sections/04_experiments}
\input{sections/05_discussion}
\input{sections/06_conclusion}

\bibliographystyle{IEEEtran}
\bibliography{references}

\input{sections/07_appendix}

\end{document}

%% file: sections/01_introduction.tex
\section{Introduction}

3D environments are essential infrastructure for embodied AI, supporting simulation, policy development, and evaluation \cite{savva2019habitat,deitke2022procthor,nasiriany2024robocasa,li2023behavior1k}. Rapid iteration requires this infrastructure to scale with diverse demands while maintaining functional plausibility and controllability. Procedural benchmarks and unsupervised environment design highlight the value of diverse, learnable environments for policy generalization \cite{cobbe2020procgen,dennis2020paired}. For generated 3D environments, the central challenge is to broaden coverage while preserving requirement satisfaction, plausible layouts, and the conditions needed for comparable task execution.

\begin{figure*}[!t]
    \centering
    \includegraphics[width=\textwidth]{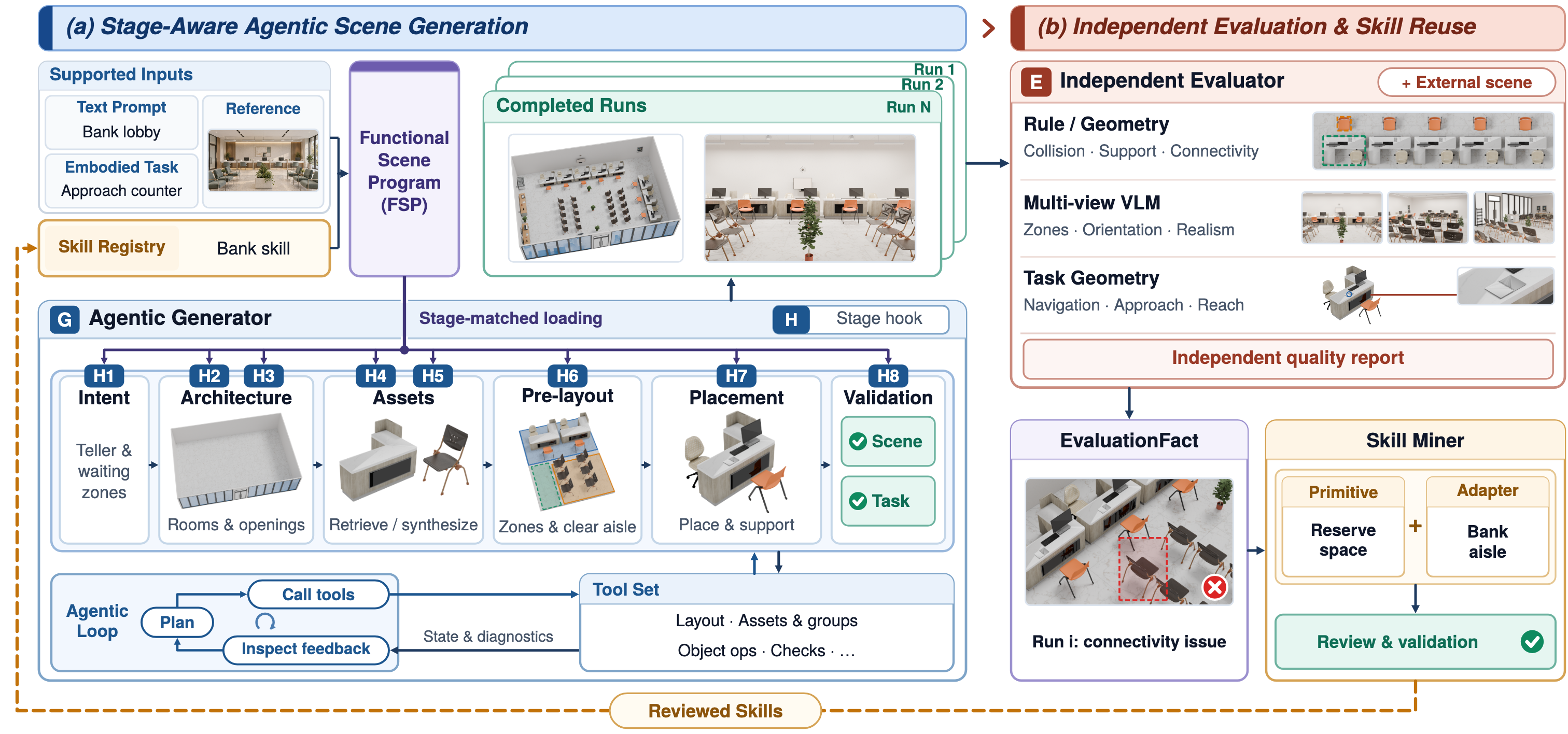}
    \caption{Agentic generation, independent evaluation, and cross-run Skill reuse. (a) A planning agent drives a plan--tool--feedback loop over six construction stages. Eight hooks supply stage-relevant FSP requirements and dispatch enabled Skill actions. (b) Independent evaluation produces quality reports and traceable EvaluationFacts for AVeG and compatible external scenes. A semi-automatic Miner matches recurring findings to registered strategies; reviewed Skills guide later runs. Scene-family construction is detailed in Fig.~\ref{fig:scene-family}.}
    \label{fig:overview}
\end{figure*}

Existing synthesis broadens scene coverage through composition rules \cite{deitke2022procthor,raistrick2024infinigenindoors}, learned layouts and scene-graph relations \cite{paschalidou2021atiss,tang2024diffuscene,zhai2023commonscenes,zhai2024echoscene}, and language-conditioned layout planning \cite{yang2024holodeck,feng2023layoutgpt,sun2025layoutvlm}. Unfamiliar domains require suitable assets and knowledge of spatial and functional organization. Language agents interleave reasoning and actions \cite{yao2023react}. Scene workflows combine planning, tool use, and intermediate critique \cite{xia2026sage,pfaff2026scenesmith,yang2025sceneweaver,celen2025idesign}, while functional specifications and executable programs make construction goals and edits explicit \cite{wang2026function2scene,wang2026scenecode}. Yet requirements couple architecture, asset selection, and layout: zoning and space reservations constrain later placement, so late conflict detection can require revisiting earlier decisions. Coverage expansion therefore needs traceable requirements that guide the relevant construction stages.

Comparable environment collections require explicit task invariants. Recent systems generate task-driven worlds \cite{wang2024robogen,wang2026embodiedgenv2} and multi-floor structures \cite{che2026mansion}. Digital cousins preserve geometric and semantic affordances across scene variations \cite{dai2025acdc}, with recent systems also supporting task variation \cite{ranawaka2026simfoundry}. Controlled layout or object variations must preserve shared task semantics and feasibility. Beyond object affordances, each environment requires valid routes, target bindings, and interaction regions.

Expanded coverage also needs comparable quality evidence. Existing evaluation examines text fidelity, physical validity, and symbolic spatial coherence \cite{tam2026sceneeval,sengupta2026scenecritic}, but geometric, visual-semantic, and task evidence capture different properties. A generator's acceptance decision alone does not establish the reliability of these judgments. Independent assessment must combine them and be calibrated against known defects and human judgments. Feedback also supports knowledge reuse through executable skill libraries in embodied agents \cite{wang2024voyager}, and verifier-guided tool and Skill libraries or reward-based adaptation in scene generation \cite{kang2026simworld,adhikari2026iarcs}. The reuse challenge is to make feedback actionable under new requirements, including those governing functional organization and domain-specific layouts.

We present AVeG, an agentic framework that couples environment expansion with explicit requirements and independently inspectable evidence (Fig.~\ref{fig:teaser}). Throughout this paper, \emph{verifiable} means that judgments on requirement satisfaction, layout plausibility, and task-condition retention under environmental changes are grounded in explicit evaluation criteria, recorded check results, and traceable evidence. Task requirements guide construction and validation and remain shared constraints during scene-family variation.

\begin{enumerate}
    \item \textbf{Stage-aware generation and knowledge reuse.} A source-traceable generator links text, task, and reference inputs to relevant construction stages and supports single-room to multi-story environments (Fig.~\ref{fig:overview}). A semi-automatic Miner forms candidate Scene Skills from evaluation evidence and successful construction experience for human review and reuse at relevant stages in later generation.
    \item \textbf{Task-preserving scene families.} Shared task constraints organize architectural, functional, object, appearance, and difficulty changes into comparable families (Fig.~\ref{fig:scene-family}). Each member receives fresh task binding and validation. Geometric measurements and fixed-agent trials characterize realized difficulty.
    \item \textbf{Independent scene-quality evaluation.} A generator-independent evaluator combines rule/geometry, multi-view visual-semantic, and embodied/task evidence from AVeG and compatible external scenes into traceable quality reports. Known defects and human judgments test diagnostic coverage and semantic agreement.
\end{enumerate}
Empirically, we evaluate AVeG along three axes: independent defect detection and human-preference calibration (Sec.~\ref{sec:rq1-eval}), generation quality against adapted baselines and Skill ablations across ordinary and long-tail scenes (Sec.~\ref{sec:rq2-gen}), and task-preserving scene-family variation with simulated humanoid navigation (Sec.~\ref{sec:rq3-family}).

%% file: sections/03_method.tex
\section{Method}

AVeG coordinates three distinct mechanisms across generation, variation, and reuse (Fig.~\ref{fig:overview}). Within a single run, a stage-aware agentic generator compiles explicit requirements and reference cues to iteratively construct and refine a scene from intermediate diagnostics (Sec.~\ref{sec:method-construction}). When an embodied task must be evaluated across varied environments, scene families derive controlled variants from validated bases, rebinding targets and revalidating shared task prerequisites (Sec.~\ref{sec:method-family}). Across runs, a generator-independent evaluator (which can also assess compatible external scenes standalone) produces traceable quality evidence that feeds a semi-automatic Skill Miner for human review and reuse in subsequent generation (Sec.~\ref{sec:method-eval}).

\subsection{Requirement-Guided Agentic Construction}
\label{sec:method-construction}

Given a text prompt, an optional embodied task, and an optional reference image, AVeG compiles the inputs into a Functional Scene Program (FSP), linking each requirement to its source input and target room or region. Bounded by available assets and simulator capabilities, the FSP distinguishes hard executable constraints on room topology, required object roles and counts, and spatial or task conditions from soft reference cues that guide asset selection and layout ranking. User-specified requirements take precedence over generated suggestions and Skill proposals, and detected specification conflicts return as revision feedback.

Construction spans six stages: intent interpretation, architecture, asset selection, pre-layout, placement and inspection, and validation (Fig.~\ref{fig:overview}). Eight stage hooks (H1--H8; Table~\ref{tab:stage-hooks}) supply relevant FSP requirements and dispatch applicable actions from enabled, reviewed Skills at decision boundaries before dependent geometry is locked in.

\input{tables/stage_hooks}

A language-model planning agent drives an iterative plan--tool--feedback loop over a modular tool set, selecting construction, modification, or diagnostic tools based on FSP requirements, current scene state, and accumulated check feedback. Tool execution performs semantic planning, geometric solving, and physical or visual checks, returning updated state and diagnostics to guide subsequent actions or targeted repair. Calls may span one or multiple stages; failed room updates roll back to the last valid room state, and the agent can revisit earlier stages whenever downstream checks reveal conflicts.

During architecture, the planner proposes room functions, dimensions, connectivity, and opening intent. A geometric solver then arranges rooms under size and adjacency constraints while verifying non-overlap and shared-wall alignment, fits doors and windows to the solved walls, and derives room-specific furnishing scopes.

For asset selection, AVeG draws object assets from BEHAVIOR-1K~\cite{li2023behavior1k}, an indexed library of 9,617 entries. Multimodal text--image retrieval selects candidates matching each planned object's category, visual appearance, and physical dimensions, using reference-image similarity when available. If no candidate meets the retrieval threshold or provides a required articulated interaction such as opening a drawer, the language model synthesizes the object via a Blender script. Retrieved or synthesized assets are bound to scene roles and multi-object functional groups using their realized dimensions. In pre-layout, task, reference, and Skill guidance partitions functional zones, places core groups, and reserves circulation aisles or interaction regions. During placement, bounded backtracking arranges remaining objects under collision, containment, and clearance constraints, placing support furniture before supported or wall-mounted items. For room finishes and illumination, AVeG selects wall and floor materials from a curated 294-material PBR library sourced from ambientCG and Poly Haven, and configures lighting according to room dimensions and function.

Invalid placements trigger bounded local retries, after which physics simulation settles object poses prior to quantity, support, and spatial-relation checks. A multi-view visual critic then inspects rendered views and returns prioritized refinement suggestions. Once terminal scene and task checks pass during validation or the tool-call budget is reached, generation outputs the traceable construction record alongside a simulation-ready scene compatible with OmniGibson~\cite{li2023behavior1k} (built on Isaac Sim).

Multi-story generation plans floor allocation and shared vertical connections, furnishes each fixed floor structure with the same loop, and assembles floor transforms, slab openings, and stairs. Building checks cover geometry and connectivity, with inter-floor route checks for task-conditioned buildings. Model roles and run settings are specified in Sec.~\ref{sec:experimental-setup}.

\subsection{Task-Preserving Environment Expansion}
\label{sec:method-family}

\begin{figure}[!t]
    \centering
    \setlength{\abovecaptionskip}{2pt}
    \includegraphics[width=\columnwidth]{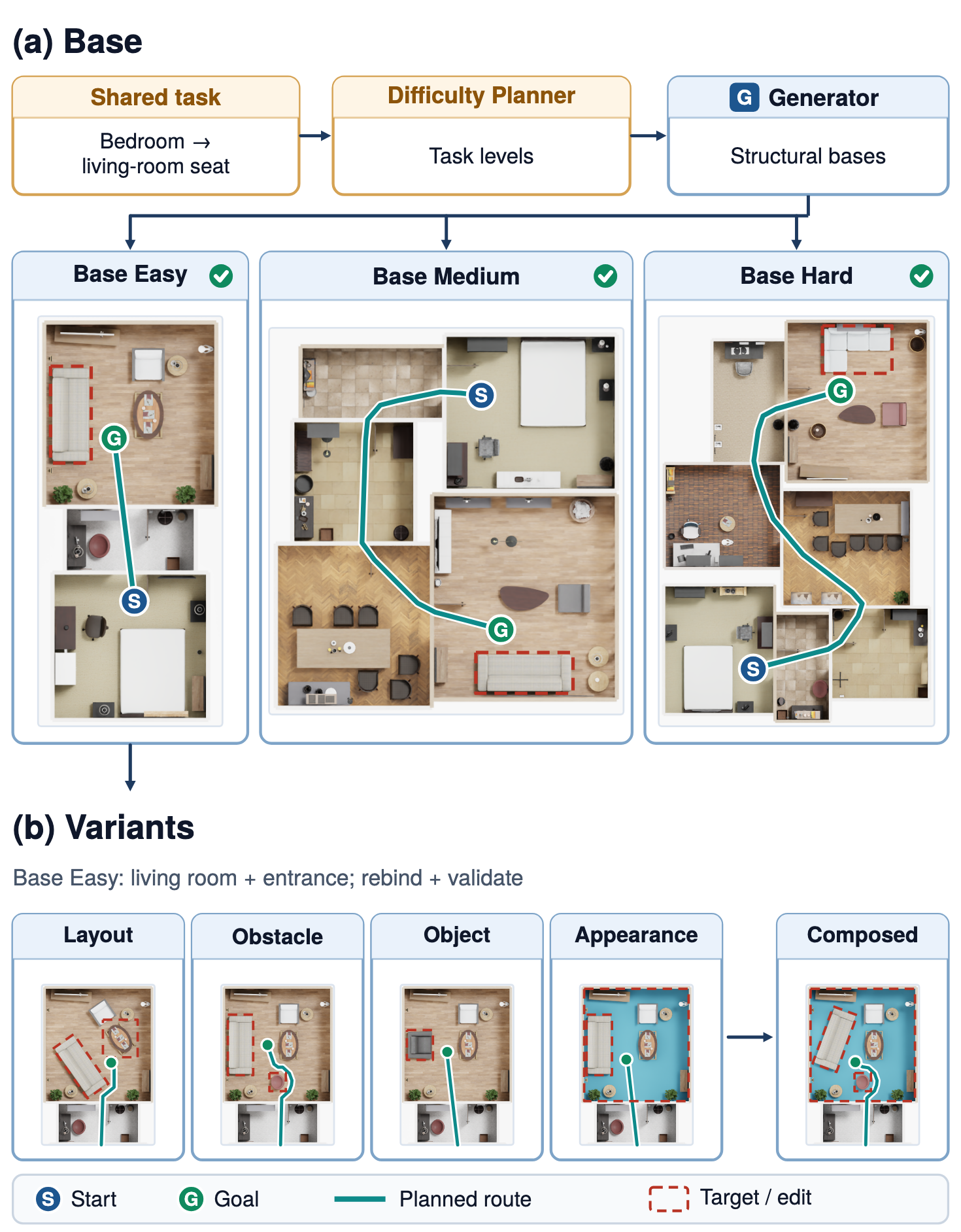}
    \caption{Scene families. (a) Three structural bases share a task across difficulty levels. (b) Qualitative variants of Base Easy alter layout, obstacles, target objects, or floor appearance; the composed member combines target pose, obstacle, and appearance edits.}
    \label{fig:scene-family}
\end{figure}

Scene families extend this construction under a shared task specifying ordered conditions, admissible categories or affordances, start/goal states, and success or handoff criteria. A separate plan controls architectural, functional, object, appearance, and difficulty factors (Fig.~\ref{fig:scene-family}). Task-relevant objects, support relations, and access regions guide furnishing before remaining contents are added. Structural changes require new bases; within each validated base, atomic variants change one declared factor and compositions combine accepted factors with their dependencies.

Every base and derived variant undergoes fresh task rebinding and full validation. Rebinding resolves task roles to updated objects, rooms, and interaction regions by matching category, location, support, and task conditions; a relocated or replaced seat, for example, must expose a valid, reachable front-approach region. Validation then verifies collision, support, walkable connectivity, affordances, routes, interaction clearance, and task relations, while recomputing realized factor changes directly from the resulting geometry so each accepted family member links its parent base, verified bindings, and check evidence.

Difficulty factors modulate route length, room transitions, structural turns, path obstacles, and inter-floor travel, including both outbound and return routes for pickup-and-return tasks. Recording planned difficulty levels, realized geometric route demands, and fixed-agent execution outcomes separately decouples geometric task validity from empirical execution difficulty (thresholds and robot protocols in Sec.~\ref{sec:family-difficulty}).

\subsection{Independent Evaluation and Knowledge Reuse}
\label{sec:method-eval}

Independent of the generator, our evaluator assesses both AVeG outputs and compatible external scenes through a unified scene interface consuming 3D geometry, semantic metadata, standardized multi-view renders, and optional task, reference, or trace context. The rule/geometry channel combines adapted SceneCritic~\cite{sengupta2026scenecritic} checks (scale, overlap, orientation, co-occurrence, and completeness) with deterministic quantity, support, and room-containment checks. The visual-semantic channel evaluates prompt fidelity, room functionality, layout coherence, spatial relationships, visual plausibility, and style consistency, adding layout-match and salient-feature coverage when a reference image is provided.

The task-geometry channel verifies walkable connectivity, opening clearance, cross-room routes, target approach accessibility, and path blockers. Approach checks cover room-relevant functional objects and shared support furniture, while manipulation-readiness checks select small supported objects by category, dimensions, and estimated mass (falling back to support surfaces when no small objects are present) and jointly verify robot base access, URDF arm-workspace reachability, and approach clearance. Metric aggregation for cross-method comparison follows Sec.~\ref{sec:rq2-gen} and Table~\ref{tab:rq1-generation-quality}.

For quantity requirements, the evaluator parses requested counts, bounds, and logical constraints over the scene, specific rooms, or functional zones, uses a language model solely to align requested object phrases with scene categories, and applies deterministic instance counting within the target scope. Across all three channels, requirement identifiers link FSP constraints to localized findings and supporting evidence, producing an independent quality report and structured EvaluationFacts for downstream diagnosis.

Recurring evaluation findings and successful construction traces allow specialized layout knowledge, such as service-counter, display, and aisle organization, to be consolidated into reusable Scene Skills. In a bank lobby, for instance, a Skill partitions service and waiting zones, places counter groups, and reserves clear aisles via hook H6 before generic furnishing begins, preventing subsequent clutter from obstructing circulation. Across runs, the semi-automatic Skill Miner aggregates recurring EvaluationFacts and composes reusable stage primitives (such as role binding, group selection, pre-layout space reservation, and group-survival checks) with domain-specific adapters into candidate Skills specifying target stage hooks, action order, applicability conditions, and validation rules. After human review and validation, approved Skills are registered in the Skill Registry to guide future generation runs.

%% file: tables/stage_hooks.tex
\begin{table}[!t]
\caption{Stage hooks (H1--H8) across the six construction stages and the decisions guided by FSP requirements or enabled Skills.}
\label{tab:stage-hooks}
\centering
\footnotesize
\setlength{\tabcolsep}{3pt}
\renewcommand{\arraystretch}{1.12}
\begin{tabular}{@{}l l >{\raggedright\arraybackslash}p{0.63\columnwidth}@{}}
\toprule
Hook & Stage & Decisions that FSP requirements or Skills can guide \\
\midrule
H1 & Intent & Extract traceable requirements and reference cues into an FSP before planning. \\
H2 & Architecture & Check room-layout topology against structural requirements before openings are cut. \\
H3 & Architecture & After openings are fitted, apply structural domain actions (e.g., partitions, entry glazing). \\
H4 & Assets & Inject required object roles, counts, and affordance or domain selection policies. \\
H5 & Assets & Bind retrieved instances to multi-object functional groups using realized asset sizes. \\
H6 & Pre-layout & Partition room functional zones, place core groups, and reserve aisles/access regions before generic furnishing. \\
H7 & Placement & Dispatch placement sub-steps (e.g., workstation surface items, wall displays) prior to final persistence. \\
H8 & Validation & Verify required groups, task routes, and terminal constraints; record traceable check evidence. \\
\bottomrule
\end{tabular}
\end{table}

%% file: sections/04_experiments.tex
\section{Experiments}

\subsection{Study Organization}
\label{sec:experimental-setup}

We organize our evaluation around three questions. First, we test evaluator reliability using controlled defects, channel ablations, human scene rankings, and four-model sensitivity (RQ1). Next, we assess generation quality and architectural coverage against external baselines and domain Skill ablations (RQ2). Finally, we test whether task-conditioned scene families preserve task prerequisites under environmental variation and whether planned difficulty predicts simulated robot execution (RQ3).

SAGE-B1K and SceneSmith-B1K denote SAGE and SceneSmith adapted to our asset library. Agentic planning and text generation use GPT-5.4; generation-time visual checks and independent language-based evaluation use Qwen3.8-Max, except in the four-model study. Generation and ranking statistics weight prompts equally. Their 95\% confidence intervals use 10,000 whole-prompt bootstrap resamples, retaining within-prompt comparisons. Family counts describe related variants; robot conditions fix the model, robot, success criteria, and budget within each action interface.

\subsection{RQ1: Independent Validation of Scene Evaluation}
\label{sec:rq1-eval}

\subsubsection{Controlled Defects and Channel Contributions}

We construct 45 single-defect variants from ten no-Skill scenes, with five instances of each of nine defects: overlap, unsupported objects, out-of-room placement, blocked openings, disconnected routes, missing required objects, separated functional pairs, incorrect orientation, and blocked approaches. Each independently verified intervention identifies its affected object, pair, opening, or region. The ten originals and 45 variants (55 scenes total) each receive four unannotated oblique views.

\input{tables/evaluator_defects}

Table~\ref{tab:rq2-evaluator-results} compares adapted SceneCritic~\cite{sengupta2026scenecritic} and SimWorld Studio~\cite{kang2026simworld} with channel ablations of our evaluator. Channel ablations evaluate individual channels and Rules+Visual; Full combines applicable alerts from all three. Comparisons align geometry, categories, quantity requirements, and available views. Our rule channel incorporates SceneCritic, whose overlap computation is also used by the SimWorld adapter.

Full detects 39/45 defects. Under this benchmark's instance-level matching, the external adapters primarily detect physical and quantity defects; Full extends coverage to containment, openings, routes, approaches, and functional relations. Adding task geometry to Rules+Visual recovers nine additional localized defects without increasing false positives. Functional-pair and orientation localization remain weak, at 1/5 and 0/5, respectively.

\subsubsection{Human Semantic Calibration}
\label{sec:human-calibration}

Five raters rank anonymous scenes from 20 prompts: 20 outputs each from SAGE-B1K, SceneSmith-B1K, and AVeG without Skills, plus six with Skills. They receive compact prompts, three requirements, and four views. Requirement satisfaction and functional organization take priority over appearance quality; ties and insufficient evidence are allowed.

\input{tables/evaluator_semantics}

Our ranking prioritizes prompt fidelity and functional layout, then uses visual plausibility and style to distinguish similarly scored candidates. External adapters weight requirement satisfaction, functional layout, and appearance quality by 0.4/0.4/0.2. Count-based scores use requirements resolvable for every candidate within the same prompt group. Agreement uses the 68 scene pairs with strict human-majority preferences, counting automatic ties as disagreement.

Our semantic ranking agrees with human preferences on 84.0\%, exceeding both adapters (Table~\ref{tab:rq2-semantic-validation}A). Rater-to-rater agreement on pairwise preferences (win, tie, or loss) is 74.2\%.

\subsubsection{Visual-Model Sensitivity}

Gemini-3.1-Pro-Preview, GPT-5.5, Kimi-K3, and Qwen3.8-Max score the same scenes using identical compact requirements, four views, and anonymous inventories. Each model scores prompt fidelity, functionality, layout coherence, spatial relationships, visual plausibility, and style consistency. We compare within-prompt ordering between every model pair using the six-dimension mean; agreement requires identical non-tied orders. Models agree on 80.6\% of comparisons (Table~\ref{tab:rq2-semantic-validation}B), while mean scores range from 0.601 to 0.782. Relative ordering is largely consistent, but score levels and some preferences differ, motivating backend-specific calibration.

\subsection{RQ2: Reliable Coverage Within and Across Runs}
\label{sec:rq2-gen}

\subsubsection{Generation Quality}

\input{tables/generation_quality}

The comparison covers 111 outputs over 28 benchmark prompts: 28 each from SAGE-B1K, SceneSmith-B1K, and AVeG without Skills, and nine each from the three Skill conditions. Methods use the same base prompt for each case. Skill conditions cover banks, museums, and car showrooms, with three cases per domain.

\begin{figure*}[!t]
    \centering
    \includegraphics[width=\textwidth]{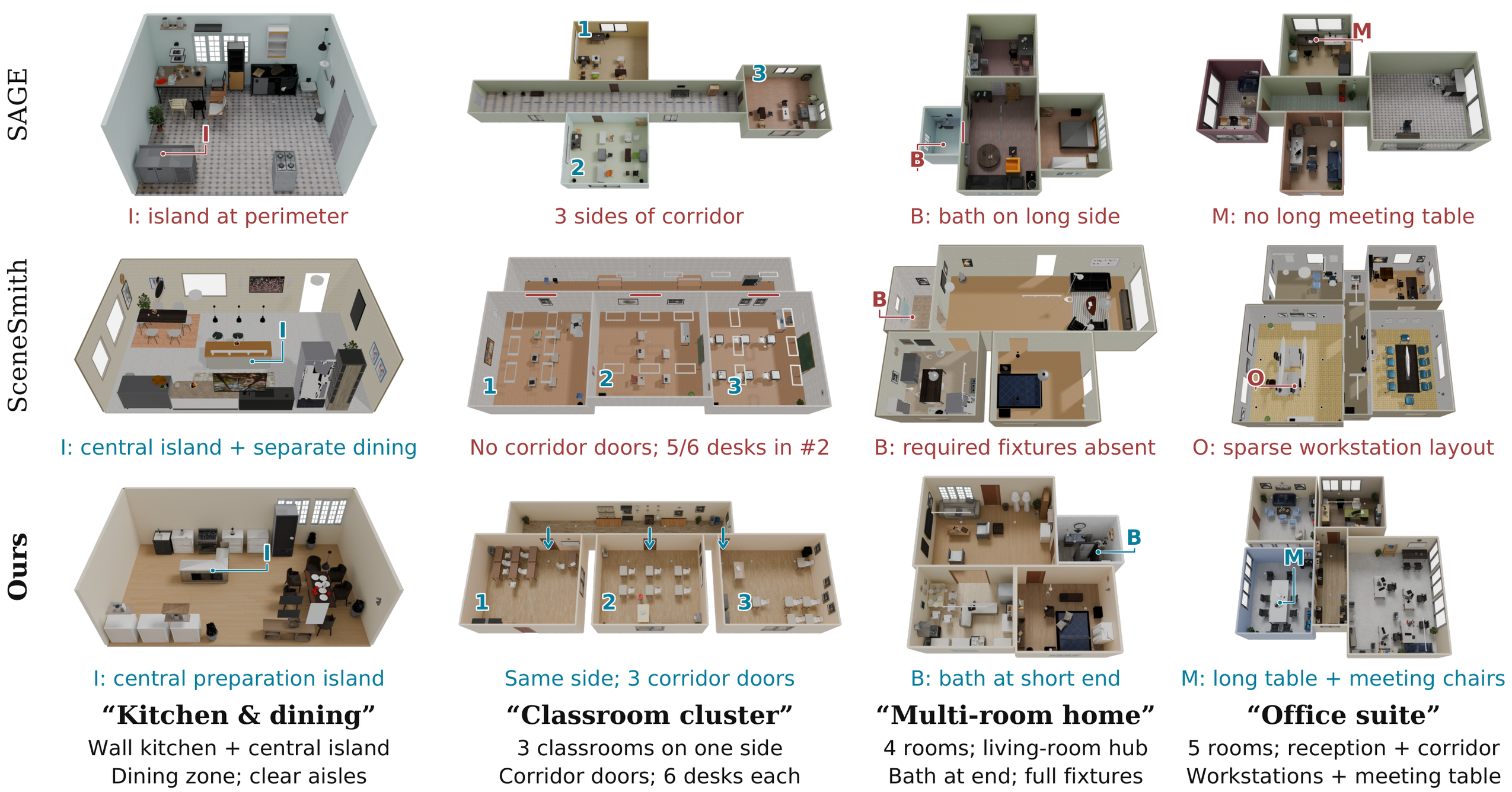}
    \caption{Ordinary environments from SAGE-B1K~\cite{xia2026sage}, SceneSmith-B1K~\cite{pfaff2026scenesmith}, and our generator without a domain Skill. Columns show a kitchen with dining area, classroom cluster, multi-room home, and office suite. Each panel uses one view; multi-room environments use whole-scene views. All methods use standardized offline renders.}
    \label{fig:qualitative-generation}
\end{figure*}

\begin{figure*}[!t]
    \centering
    \includegraphics[width=0.8\textwidth]{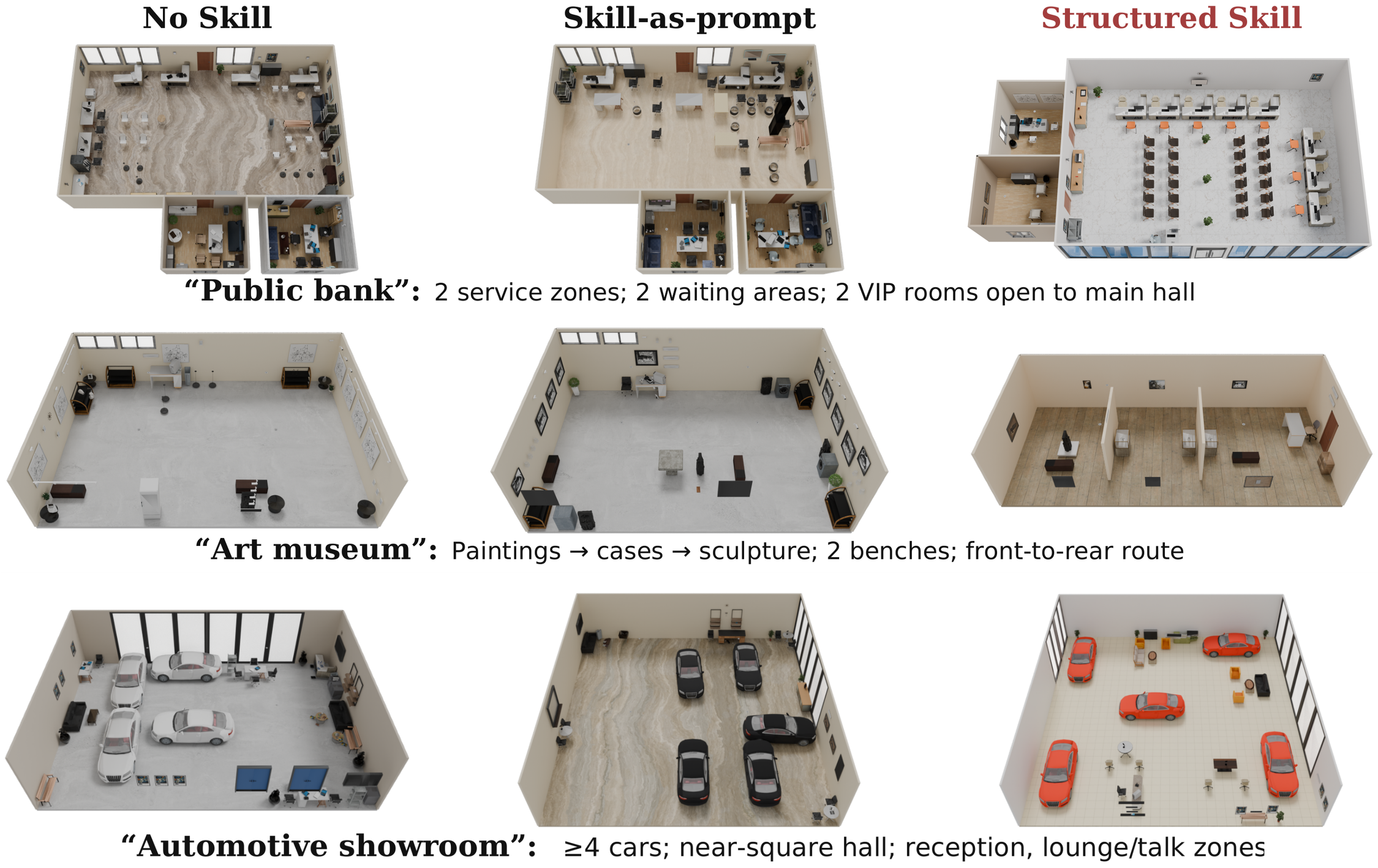}
    \caption{AVeG results for a bank, an art museum, and an automotive showroom (rows). Columns compare generation without a Skill, with a Skill supplied as a prompt, and with a structured Skill. Key requirements appear below each row. All panels use standardized offline renders.}
    \label{fig:longtail-generation}
\end{figure*}

Rule averages available collision, support, containment, and count-satisfaction checks, using shared resolvable count requirements. Visual weights requirement satisfaction, functional layout, and appearance quality by 0.4/0.4/0.2. Functional layout averages functionality, layout coherence, and spatial relationships; appearance quality weights visual plausibility and style consistency by 0.8/0.2.

Task geometry uses $T=(N+A+M)/3$: $N$ averages applicable main connected-region coverage, opening-clearance, and cross-room-route checks, using a 0.25\,m robot radius and 0.10\,m grid. $A$ is the reachable-approach fraction over all eligible functional/support objects; $M$ is the fraction of eligible manipulation targets jointly satisfying base access, URDF-derived arm reach, and clearance. Together, $T$ measures geometric prerequisites for navigation, target approach, and manipulation.

Without Skills, AVeG achieves the highest mean on all three layers across the 28-prompt benchmark (Table~\ref{tab:rq1-generation-quality}A), demonstrating stronger requirement satisfaction, functional organization, and geometric readiness than both adapted external generators.

Consistent with the automatic rankings, the blind study in Sec.~\ref{sec:human-calibration} favors no-Skill AVeG over both external generators on most prompts, and structured Skills over no Skill on most of the six prompts containing both conditions.

\subsubsection{Structured Skills in Long-Tail Environments}

We compare ways to reuse domain construction knowledge, testing whether textual guidance at generation start or during later repair achieves the quality of stage-specific actions. No Skill omits the tested domain Skill. Skill-as-prompt supplies knowledge at generation start, disabling dedicated Skill actions while retaining ordinary generation, checking, and repair. Delayed Skill supplies the same domain text after every room's initial furnishing is committed, using the same 15-tool-call total budget for generation and repair. Structured Skills execute construction actions at their designated stages to organize functional groups and circulation.

Each domain uses six development prompts with three scenes per prompt (18 scenes), reusing the prompts across Skill iterations. Testing uses three disjoint held-out prompts per domain. Skills are fixed before testing; each evaluated condition contributes one output per held-out case.

On the nine held-out long-tail prompts (Table~\ref{tab:rq1-generation-quality}B), structured Skills achieve the highest scores across all three layers and exceed delayed text by 32.6 visual-semantic points (paired 95\% interval: 19.4--45.7). Neither textual condition shows a clear gain over no Skill across the three layers, and the two text conditions show no clear separation. Coupling reusable domain knowledge to stage-specific construction actions therefore organizes functional groups and circulation far more effectively than textual guidance alone.

\subsubsection{Requirement and Architectural Coverage}

\begin{figure}[!t]
    \centering
    \includegraphics[width=\columnwidth]{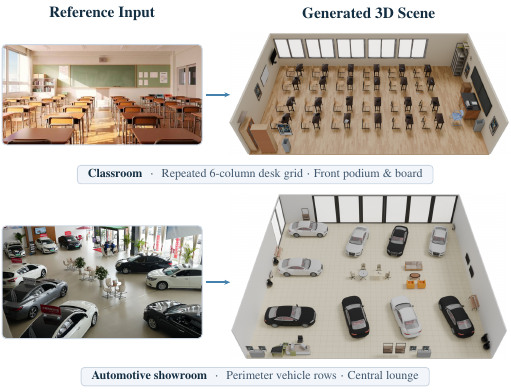}
    \caption{Reference-conditioned generation. Visual observations from a reference photograph (left) guide repeated object groups, room proportions, and spatial organization in the generated 3D scene (right).}
    \label{fig:reference-showcase}
\end{figure}

Text-driven cases span single rooms and multi-room environments (Fig.~\ref{fig:qualitative-generation}). Reference-conditioned examples illustrate how visual observations guide repeated groups and spatial organization in classrooms and car showrooms (Fig.~\ref{fig:reference-showcase}).

\begin{figure}[!t]
    \centering
    \includegraphics[width=\columnwidth]{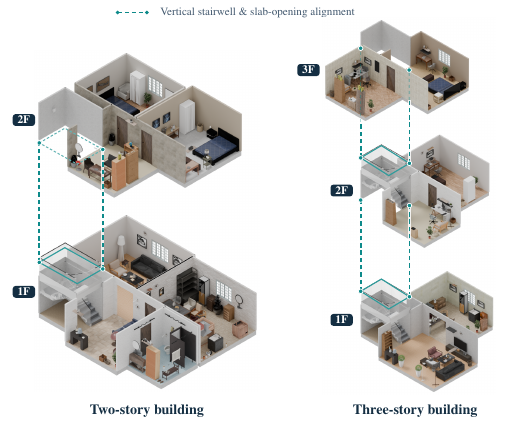}
    \caption{Multi-story architectural generation. Exploded views of furnished two-story (left) and three-story (right) buildings; vertical dashed guides align the stairwell and slab openings across floors (\textbf{1F}--\textbf{3F}; buildings shown at different display scales).}
    \label{fig:multistory-showcase}
\end{figure}

The furnished two- and three-story examples extend architectural coverage with aligned vertical stairwell circulation across floors (Fig.~\ref{fig:multistory-showcase}). Task-conditioned construction is demonstrated by the same six bases evaluated in RQ3, all with valid bindings and checked interaction/route prerequisites (Table~\ref{tab:rq3-family-validity}). The following study examines whether variation preserves shared task conditions.

\subsection{RQ3: Task-Preserving Families and Embodied Evaluation}
\label{sec:rq3-family}

We study seat-front navigation (T1) and the support, approach, and return-route conditions of tabletop vase retrieval (T2). Each uses three single-story bases with three, five, and seven rooms. T1 has eleven atomic variants and one composition per base; T2 has nine and one, preserving the vase category.

\subsubsection{Environmental Coverage with Task Preservation}

All declared variants are realized across object pose/asset, functional layout, obstacles, clutter, materials, and lighting, with additional seat-category changes for T1. Independent checks confirm valid bindings, reachable interaction regions, and required relations in all 72 members; T2 also retains table support and outbound/return connectivity (Table~\ref{tab:rq3-family-validity}A). Validity labels are unchanged when the 0.05\,m free-space grid is halved, using a 0.25\,m robot radius.

\input{tables/family_validity}

\begin{figure*}[!t]
    \centering
    \includegraphics[width=\textwidth]{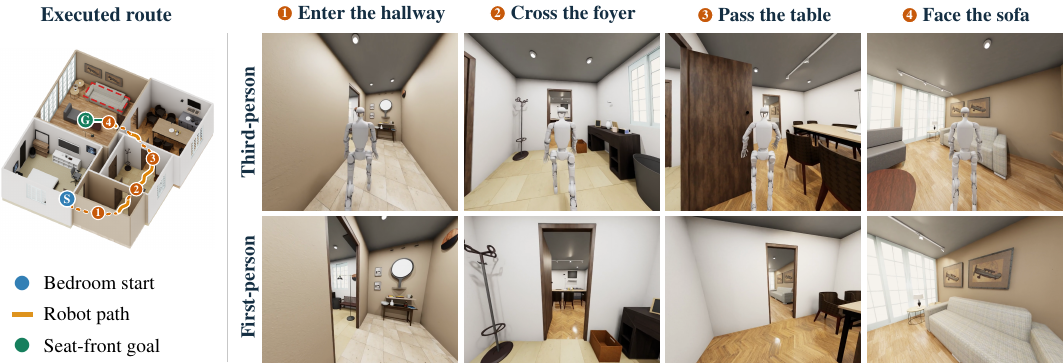}
    \caption{Seat-front navigation (T1) in a five-room AVeG scene. Dashed segments indicate occlusions along the simulated G1's path. Each numbered point corresponds to a pair of synchronized views on the right.}
    \label{fig:seat-navigation}
    \par\vspace{7pt}
    \includegraphics[width=\textwidth]{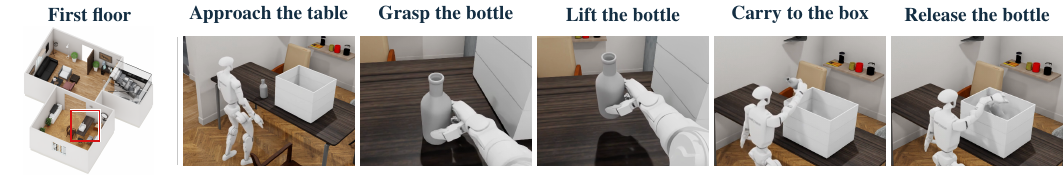}
    \caption{Contact-assisted pick-and-place in a three-story AVeG scene. The red box marks the dining table on the first floor. A simulated G1 grasps a water bottle and releases it into a box.}
    \label{fig:bottle-transfer}
\end{figure*}

\subsubsection{Rebinding and Final Validation}

Two paired ablations test how rebinding and final validation preserve task conditions after environmental changes. First, we fix all 66 variant geometries and base start/return positions and compare retaining base bindings with rebinding the task to current objects and interaction regions. Fresh binding increases valid instances from 53/66 to 66/66 (Table~\ref{tab:rq3-family-validity}A), resolving stale bindings after target replacement or relocation.

Second, we compare local placement/stability checks with the same checks plus final task validation on 24 controlled and 40 independently verified natural candidates. Local checks accept all 24 controlled edits, including blocked mandatory doors, obstructed seat fronts, and removal of required table support. Final validation rejects all 12 task-invalid candidates while accepting all 12 valid controlled and 40 valid natural candidates (Table~\ref{tab:rq3-family-validity}B). Rebinding keeps task grounding synchronized with edited geometry, and final validation filters out edits that break task prerequisites.

\subsubsection{Difficulty Planning and Robot Execution}
\label{sec:family-difficulty}

Difficulty labels are independent of robot outcomes. Easy requires room transitions, structural turns, and route length not to exceed 2, 1, and 6\,m, respectively. Hard reaches at least two thresholds: five transitions, three turns, and 13\,m; other cases are Medium. Generated bases across the three planned difficulty levels require two, four, and six mandatory room transitions, respectively, producing increasing geometric route demand within task-valid environments (Table~\ref{tab:rq3-family-execution}).

\input{tables/family_execution}

All 39 T1 members receive five initial headings, yielding 195 trials per interface. Both use Qwen3.8-Max and a simulated 29-joint G1/SONIC robot with first-person images, occupancy maps, start/goal-annotated overhead views, base-specific route demonstrations, and room/door memory. The walking and turning interface permits bounded motions; the local navigation interface adds navigation to model-selected visible waypoints within 4\,m. Trials allow two hours and 320 decision/motion calls. Execution stops successfully upon reaching the seat-front approach region with sufficient clearance and correct facing. In the five-room example (Fig.~\ref{fig:seat-navigation}), the robot walks between the coffee table and the sofa, then turns to face the sofa.

Within these task-validated families, navigation success decreases monotonically with planned difficulty under both interfaces. Together with factor realization and task-condition retention, this behavioral ordering enables controlled embodied evaluation across varied layouts and difficulty levels.

Separately, Fig.~\ref{fig:bottle-transfer} illustrates a scripted manipulation sequence in a generated dining area.

%% file: tables/evaluator_defects.tex
\begin{table}[t]
\caption{External evaluators and AVeG channel ablations on 45 controlled defects: nine types, five instances per type.}
\label{tab:rq2-evaluator-results}
\centering
\small
\setlength{\tabcolsep}{2.5pt}
\begin{tabular*}{\columnwidth}{@{\extracolsep{\fill}}lrrr@{}}
\toprule
Evaluator & Detect $\uparrow$ & Locate $\uparrow$ & FP $\downarrow$ \\
\midrule
SceneCritic & 10/45 & 10/45 & 2/10 \\
SimWorld Studio & 15/45 & 15/45 & 2/15 \\
\midrule
Ours (Rules) & 20/45 & 20/45 & 2/20 \\
Ours (Visual) & 18/45 & 13/45 & 1/45 \\
Ours (Task geometry) & 15/45 & 15/45 & 0/15 \\
Ours (Rules + Visual) & 30/45 & 27/45 & 3/45 \\
\textbf{Ours (Full)} & 39/45 & 36/45 & 3/45 \\
\bottomrule
\end{tabular*}
\par\smallskip
\begin{minipage}{\columnwidth}\footnotesize
Detect: correct defect type and room. Locate additionally identifies the target.
FP: false alerts / paired normal-target checks. The Task condition uses
geometric prechecking.
\end{minipage}
\end{table}

%% file: tables/evaluator_semantics.tex
\begin{table}[t]
\caption{Ordering agreement on a shared evaluation set of 20 prompts and 66 scenes: human calibration (A) and visual-model sensitivity (B).}
\label{tab:rq2-semantic-validation}
\centering
\small
\setlength{\tabcolsep}{3pt}
\begin{tabular*}{\columnwidth}{@{\extracolsep{\fill}}lrr@{}}
\toprule
\multicolumn{3}{@{}l}{\textit{A. Human calibration (5 raters)}} \\
Evaluator & Agreement (\%) $\uparrow$ & 95\% CI \\
\midrule
SceneCritic & 44.3 & 29.8--59.0 \\
SimWorld Studio & 61.7 & 44.7--78.1 \\
\textbf{Ours, semantic} & 84.0 & 75.8--91.8 \\
\midrule
\multicolumn{3}{@{}l}{\textit{B. Four-model sensitivity}} \\
Comparison & Agreement (\%) $\uparrow$ & 95\% CI \\
\midrule
Between models & 80.6 & 72.2--87.8 \\
\bottomrule
\end{tabular*}
\par\smallskip
\begin{minipage}{\columnwidth}\footnotesize
Agreement: identical non-tied order for two scenes within a prompt.
A compares evaluator and human rankings; B compares model rankings.
Rates and bootstrap CIs weight prompts equally.
\end{minipage}
\end{table}

%% file: tables/generation_quality.tex
\begin{table}[!t]
\caption{Generation quality (0--100): means and 95\% prompt-bootstrap intervals on the full 28-prompt set (A) and the 9-prompt held-out long-tail Skill subset (B).}
\label{tab:rq1-generation-quality}
\centering
\small
\setlength{\tabcolsep}{2pt}
\renewcommand{\arraystretch}{1.15}
\begin{tabular*}{\columnwidth}{@{\extracolsep{\fill}}lccc@{}}
\toprule
Method & Rule $\uparrow$ & Visual $\uparrow$ & Task geom.~$\uparrow$ \\
\midrule
\multicolumn{4}{@{}p{\columnwidth}@{}}{\raggedright\textit{A. Full evaluation set (28 prompts: ordinary and long-tail)}} \\
SAGE-B1K & \shortstack{84.6\\{\footnotesize [81.4, 87.5]}} & \shortstack{57.4\\{\footnotesize [49.3, 65.7]}} & \shortstack{59.6\\{\footnotesize [53.1, 66.0]}} \\
\addlinespace[2pt]
SceneSmith-B1K & \shortstack{88.7\\{\footnotesize [86.5, 90.7]}} & \shortstack{53.6\\{\footnotesize [46.5, 61.4]}} & \shortstack{67.9\\{\footnotesize [60.6, 74.6]}} \\
\addlinespace[2pt]
Ours (no Skill) & \shortstack{90.9\\{\footnotesize [89.0, 92.6]}} & \shortstack{76.1\\{\footnotesize [69.0, 83.0]}} & \shortstack{74.4\\{\footnotesize [68.2, 80.4]}} \\
\midrule
\multicolumn{4}{@{}p{\columnwidth}@{}}{\raggedright\textit{B. Held-out long-tail Skill subset (9 prompts: banks, museums, car showrooms)}} \\
SAGE-B1K & \shortstack{80.4\\{\footnotesize [75.6, 84.7]}} & \shortstack{54.6\\{\footnotesize [40.8, 68.9]}} & \shortstack{62.6\\{\footnotesize [50.9, 73.0]}} \\
\addlinespace[2pt]
SceneSmith-B1K & \shortstack{88.9\\{\footnotesize [85.8, 92.6]}} & \shortstack{50.3\\{\footnotesize [39.9, 64.1]}} & \shortstack{76.2\\{\footnotesize [63.3, 86.3]}} \\
\addlinespace[2pt]
Ours (no Skill) & \shortstack{88.0\\{\footnotesize [85.0, 91.1]}} & \shortstack{61.5\\{\footnotesize [51.0, 72.7]}} & \shortstack{69.0\\{\footnotesize [57.6, 78.9]}} \\
\addlinespace[2pt]
Ours (Skill-as-prompt) & \shortstack{87.9\\{\footnotesize [83.6, 92.4]}} & \shortstack{60.4\\{\footnotesize [46.3, 73.2]}} & \shortstack{71.7\\{\footnotesize [61.5, 82.7]}} \\
\addlinespace[2pt]
Ours (delayed Skill) & \shortstack{89.6\\{\footnotesize [85.3, 93.6]}} & \shortstack{62.8\\{\footnotesize [51.9, 72.9]}} & \shortstack{69.0\\{\footnotesize [61.1, 76.3]}} \\
\addlinespace[2pt]
Ours (with Skill) & \shortstack{91.4\\{\footnotesize [85.2, 96.8]}} & \shortstack{95.4\\{\footnotesize [89.2, 100.0]}} & \shortstack{81.4\\{\footnotesize [66.0, 93.5]}} \\
\bottomrule
\end{tabular*}
\end{table}

%% file: tables/family_validity.tex
\begin{table}[t]
\caption{Task-condition retention and per-member mechanisms. T1: seat approach; T2: tabletop pickup-and-return conditions. Each task spans three structural bases.}
\label{tab:rq3-family-validity}
\centering
\small
\setlength{\tabcolsep}{2.5pt}
\begin{tabular*}{\columnwidth}{@{\extracolsep{\fill}}lrrrr@{}}
\toprule
\multicolumn{5}{@{}l}{\textit{A. Coverage, validity, and paired rebinding}} \\
Task & \shortstack{Valid\\members} & \shortstack{Realized\\variants} & \shortstack{Old\\binding} & \shortstack{Fresh\\binding} \\
\midrule
T1 & 39/39 & 36/36 & 26/36 & 36/36 \\
T2 & 33/33 & 30/30 & 27/30 & 30/30 \\
Total & 72/72 & 66/66 & 53/66 & 66/66 \\
\bottomrule
\end{tabular*}
\par\smallskip
\begin{tabular*}{\columnwidth}{@{\extracolsep{\fill}}lrrr@{}}
\toprule
\multicolumn{4}{@{}l}{\textit{B. Candidate acceptance with final task validation}} \\
Candidate set & $n$ & Local & +Task \\
\midrule
Controlled, valid & 12 & 12 & 12 \\
Controlled, invalid & 12 & 12 & 0 \\
Natural, valid & 40 & 40 & 40 \\
\bottomrule
\end{tabular*}
\par\smallskip
\begin{minipage}{\columnwidth}\footnotesize
A: validity requires geometric task conditions and a valid current binding;
rebinding is paired on child scenes. Realization is verified against each factor's declared criterion.
B: counts are accepted candidates under common local checks, with or without
the final task check.
\end{minipage}
\end{table}

%% file: tables/family_execution.tex
\begin{table}[t]
\caption{Geometric task demand and simulated robot success across T1 difficulty levels.}
\label{tab:rq3-family-execution}
\centering
\small
\setlength{\tabcolsep}{2pt}
\begin{tabular*}{\columnwidth}{@{\extracolsep{\fill}}lrrr@{}}
\toprule
Difficulty & Route (m) & \shortstack{Walking\\and turning} & \shortstack{Local\\navigation} \\
\midrule
Easy & 4.09 & 23/65 (35.4) & 48/65 (73.8) \\
Medium & 10.05 & 9/65 (13.8) & 31/65 (47.7) \\
Hard & 14.33 & 5/65 (7.7) & 25/65 (38.5) \\
\midrule
Total & -- & 37/195 (19.0) & 104/195 (53.3) \\
\bottomrule
\end{tabular*}
\par\smallskip
\begin{minipage}{\columnwidth}\footnotesize
Route: mean geometric path length across the 13 members of each difficulty
group. Success: count/attempts (\%), five initial headings per member.
Local navigation adds waypoint commands to walking and turning. Both settings receive
maps, annotated overhead views, and route demonstrations.
\end{minipage}
\end{table}

%% file: sections/05_discussion.tex
\section{Discussion and Limitations}

The Skill comparison supports coupling domain knowledge to stage-specific construction actions while layouts remain adjustable. The family ablations show that local placement and stability checks do not establish task-condition retention: rebinding grounds the shared task in current objects and interaction regions, and final validation detects changes that break its feasibility conditions.

Evaluation reliability depends on defect specificity, observation coverage, and model configuration. Remaining localization errors concern instance-specific functional pairs and orientations. Scores vary across backends, motivating backend-specific calibration. The evaluator studies assess defect diagnosis and semantic preference, while the extended manipulation metric measures geometric readiness and requires calibration against kinematic feasibility and executed manipulation. In the family study, pickup-and-return validation covers support, approach, and route prerequisites; robot execution in simulation evaluates navigation with map and demonstration assistance.

Skill adaptation remains semi-automatic and partly domain-specific, with review and validation overhead. Reference-conditioned and multi-story cases demonstrate qualitative coverage, with count and appearance mismatches in reference outputs. Family variants share one base architecture per task and structural scale. Broader studies can measure usable-scene yield and cost across all attempts, and compare reference conditioning with caption-only inputs. Cross-floor structural and execution tests, plus additional base architectures and robot policies, would extend the evidence for architectural coverage and difficulty control.

%% file: sections/06_conclusion.tex
\section{Conclusion}

We presented AVeG, an agentic framework for generating verifiable, task-aware 3D simulation environments and task-preserving scene families. Our experiments point to two broader lessons for automated environment generation. First, translating reusable domain knowledge into stage-specific executable actions, including asset selection policies, functional zoning, core group placement, and aisle reservation, substantially outperforms prompting or post-hoc textual repair on held-out prompts in the three evaluated domains. Second, preserving task feasibility across scene variations requires explicitly rebinding task roles to edited objects and validating end-to-end interaction prerequisites, because local placement and physics checks alone miss broken routes and obstructed interaction regions. Combined with generator-independent multi-channel evaluation, these mechanisms provide a verifiable foundation for scaling controlled embodied AI benchmarks and training environments.

%% file: sections/07_appendix.tex
\clearpage
\twocolumn[{%
  \begin{center}
    {\LARGE\bfseries AVeG: Agentic Generation of Verifiable and Task-Aware\\Simulation Environments for Embodied AI}\\[0.55em]
    {\large\scshape Appendix}\\[1.1em]
  \end{center}
}]
\setcounter{section}{0}
\renewcommand{\thesection}{\Alph{section}}
\renewcommand{\thesectiondis}{\Alph{section}.}
\renewcommand{\thesubsection}{\thesection.\arabic{subsection}}
\renewcommand{\thesubsectiondis}{\thesection.\arabic{subsection}}

\section{Benchmark Prompts, Baseline Adaptation, and Rendering Protocol}
\label{app:prompts-protocol}

\subsection{28-Prompt Evaluation Benchmark}
Table~\ref{tab:app-prompts} summarizes the 28-prompt evaluation suite used in RQ2 (Table~\ref{tab:rq1-generation-quality}), spanning six ordinary scene types (18 prompts) and three specialized long-tail domains (10 prompts). For each of the three long-tail domains (banks, museums, and car showrooms), six separate development prompts (18 scenes per iteration) are used during Skill development, while three disjoint held-out prompts per domain (nine prompts total) form the Panel~B Skill comparison.

\begin{table}[!htbp]
\caption{Summary of the 28-prompt generation benchmark (18 ordinary, 10 long-tail; 9 held-out prompts used for the Panel~B Skill comparison).}
\label{tab:app-prompts}
\centering
\footnotesize
\setlength{\tabcolsep}{3pt}
\renewcommand{\arraystretch}{1.12}
\begin{tabular}{@{}l c >{\raggedright\arraybackslash}p{0.58\columnwidth}@{}}
\toprule
Category & Count & Representative scope and requirements \\
\midrule
\multicolumn{3}{@{}l}{\textit{Ordinary environments (18 prompts)}} \\
Bedroom & 3 & Sleeping, storage, reading, clear paths; exact bed/nightstand and window counts. \\
Kitchen \& dining & 3 & Wall kitchen, preparation island, separate dining set (4 chairs), clear aisles. \\
Living room & 3 & Conversation seating (sofa, armchairs, coffee table), media/storage, clear flow. \\
Multi-room home & 3 & 3--4 rooms; living-room hub with side/end room topology and full bath fixtures. \\
Classroom cluster & 3 & Shared corridor with 3 classrooms on one side, corridor doors, 6 desks each. \\
Office suite & 3 & 5 rooms (reception, corridor, work rooms, meeting room with long table). \\
\midrule
\multicolumn{3}{@{}l}{\textit{Long-tail environments (10 prompts; 9 held-out for Skills)}} \\
Bank lobby & 3 & Service teller zones, waiting groups, clear circulation aisles, VIP rooms. \\
Art museum & 3 & Wall paintings, display cases, focal sculpture, visitor benches, front-to-rear route. \\
Car showroom & 4 & Display vehicles, reception, lounge/negotiation zones, vehicle inspection aisles. \\
\bottomrule
\end{tabular}
\end{table}

\subsection{Baseline Adaptation and Standardized Rendering}
To isolate layout and planning quality from differences in 3D asset generators during the RQ2 comparison, \textbf{SAGE-B1K}, \textbf{SceneSmith-B1K}, and AVeG retrieve object assets solely from the same indexed BEHAVIOR-1K library, adapting upstream SAGE~\cite{xia2026sage} and SceneSmith~\cite{pfaff2026scenesmith} while preserving each method's native planning, tool-use, and refinement loops. All evaluated outputs across methods are converted into a shared scene representation and rendered in OmniGibson (built on Isaac Sim) under a standardized offline multi-view protocol: four unannotated oblique views spaced at $0^\circ$, $90^\circ$, $180^\circ$, and $270^\circ$ azimuth (whole-scene framing for multi-room environments, room-level framing for single rooms), with method identities, generation traces, and other evaluation channels hidden from both human raters and VLM judges.

\section{Evaluation Framework and Human Blind-Ranking Protocol}
\label{app:rubrics}

\subsection{Three-Channel Evaluation System}
AVeG evaluates generated scenes through three complementary, generator-independent channels (Table~\ref{tab:app-vlm-rubric}):
\begin{itemize}
    \item \textbf{Rule / Geometry channel.} For defect diagnosis (RQ1), the full rule channel combines adapted SceneCritic~\cite{sengupta2026scenecritic} symbolic checks (scale, overlap, orientation, co-occurrence, completeness) with deterministic quantity, support/grounding, and room-containment checks. For cross-method generation comparison (Table~\ref{tab:rq1-generation-quality}), the composite \emph{Rule} score averages the four universally comparable checks: collision-free rate (\texttt{Coll.}), support/grounding validity (\texttt{Supp.}), room-boundary containment (\texttt{Bound.}), and shared-scope prompt count satisfaction (\texttt{Count}).
    \item \textbf{Visual-Semantic channel.} Using the four standardized oblique views and an anonymized object inventory, a VLM judge scores six dimensions from $0$ to $1$. Following Sec.~\ref{sec:rq2-gen}, the composite \emph{Visual} score weights \emph{requirement satisfaction} (prompt fidelity, \texttt{PF}), \emph{functional layout} (mean of room functionality \texttt{RF}, layout coherence \texttt{LC}, and spatial relations \texttt{SR}), and \emph{appearance quality} ($0.8 \times \text{visual plausibility } \texttt{VP} + 0.2 \times \text{style consistency } \texttt{SC}$) by $0.4 / 0.4 / 0.2$. When a reference image is provided, two reference-specific dimensions (layout match and salient-feature coverage) are additionally scored; otherwise they are marked not applicable without penalty.
    \item \textbf{Embodied Task-Geometry channel.} Using a $0.25$\,m robot radius and $0.10$\,m navigation grid, this channel computes $T = (N + A + M)/3$, combining navigation connectivity ($N$: main connected-region coverage, opening clearance, and cross-room routes), approach accessibility ($A$: reachable approach fraction over eligible functional and support objects), and manipulation geometric readiness ($M$: fraction of eligible manipulation targets jointly satisfying base access, URDF-derived arm workspace reach, and clearance).
\end{itemize}

\begin{table*}[!t]
\caption{Unified specification of AVeG's three-channel evaluation framework and score aggregation used in Table~\ref{tab:rq1-generation-quality}.}
\label{tab:app-vlm-rubric}
\centering
\footnotesize
\setlength{\tabcolsep}{4pt}
\renewcommand{\arraystretch}{1.12}
\begin{tabular*}{\textwidth}{@{\extracolsep{\fill}}l l c >{\raggedright\arraybackslash}p{0.46\textwidth}@{}}
\toprule
Channel & Sub-metric (abbr.) & Weight / role & Evaluation criteria \\
\midrule
\multirow{4}{*}{Rule} & Collision-free (\texttt{Coll.}) & Equal (1/4) & Fraction of evaluated object pairs passing the bounding-overlap check. \\
 & Support / grounding (\texttt{Supp.}) & Equal (1/4) & Fraction of eligible objects resting on the floor or a valid support surface. \\
 & Containment (\texttt{Bound.}) & Equal (1/4) & Fraction of objects strictly contained within room boundaries. \\
 & Count satisfaction (\texttt{Count}) & Equal (1/4) & Satisfaction of explicit prompt count requirements over shared resolvable items. \\
\midrule
\multirow{6}{*}{Visual} & Prompt fidelity (\texttt{PF}) & Req. (0.40) & Satisfaction of explicit prompt requirements only; unspecified details not penalized. \\
 & Room functionality (\texttt{RF}) & Func. (0.40/3) & Presence of plausible key functional objects for each target room or domain. \\
 & Layout coherence (\texttt{LC}) & Func. (0.40/3) & Natural functional grouping, zoning, circulation flow, and overall usability. \\
 & Spatial relations (\texttt{SR}) & Func. (0.40/3) & Adherence to explicit and common-sense spatial and facing relationships. \\
 & Visual plausibility (\texttt{VP}) & App. ($0.20\times 0.8$) & Absence of obvious floating, interpenetration, scale distortion, or blocking occlusion. \\
 & Style consistency (\texttt{SC}) & App. ($0.20\times 0.2$) & Visual and stylistic coherence across furniture, fixtures, and finishes. \\
\midrule
\multirow{3}{*}{Task} & Navigation ($N$) & Equal (1/3) & Mean of connected walkable area, door/opening clearance, and cross-room routes. \\
 & Accessibility ($A$) & Equal (1/3) & Reachable-approach ratio over eligible functional and support objects. \\
 & Manipulation ($M$) & Equal (1/3) & Joint base-access, URDF arm-reach, and clearance ratio over eligible targets. \\
\bottomrule
\end{tabular*}
\end{table*}

\subsection{Human Blind-Ranking Protocol}
Five independent raters ranked anonymous candidate scenes across 20 prompts (66 scenes total: 20 each from SAGE-B1K, SceneSmith-B1K, and AVeG without Skills, plus six with structured Skills). Candidate ordering within each prompt was deterministically randomized and blinded to method identity. For each prompt, raters received a compact description, three explicit requirements, and the four standardized oblique views.

Raters were instructed to prioritize \emph{requirement satisfaction} and \emph{functional organization} over appearance quality. Explicit ties were allowed for comparable candidates, and an ``insufficient evidence'' (\texttt{U}) label was allowed when views could not support a judgment (\texttt{U} is excluded from consensus rather than treated as a tie). A pairwise consensus preference requires at least three complete ratings, at least two votes, and strictly more than half of non-\texttt{U} votes, without forcing cyclic majorities into a total order. Automatic agreement (Table~\ref{tab:rq2-semantic-validation}A) is evaluated on the 68 pairs with strict human-majority preferences, weighting prompts equally and counting automatic ties as disagreement.

\section{Fine-Grained Diagnostics, Scene Scale, and Generation Runtime}
\label{app:diagnostics}

\subsection{Per-Defect Breakdown on the 45 Controlled Defects}
Table~\ref{tab:app-defects} expands Table~\ref{tab:rq2-evaluator-results} across all nine defect types (five verified instances each). The breakdown clarifies how the three evaluation channels complement one another: the \emph{Rules} channel detects and localizes all physical and count defects (D1, D2, D3, D6: 20/20); \emph{Task geometry} detects and localizes all accessibility and routing defects (D4, D5, D9: 15/15 with zero false positives); and the \emph{Visual} channel uniquely covers semantic layout defects (D7, D8). Localization remains weakest on D7 (1/5) and D8 (0/5) because four global oblique views often occlude small-object front faces and fine-grained pairwise alignments.

\begin{table*}[!t]
\caption{Per-defect controlled evaluation breakdown (five instances per defect type, 45 total). Entries show Detect/Locate counts out of 5; the bottom row reports totals out of 45 and paired false positives (FP) on the corresponding uncorrupted baseline scenes.}
\label{tab:app-defects}
\centering
\footnotesize
\setlength{\tabcolsep}{3pt}
\renewcommand{\arraystretch}{1.12}
\begin{tabular*}{\textwidth}{@{\extracolsep{\fill}}llccccccc@{}}
\toprule
Code & Defect type & SceneCritic & SimWorld & Rules & Visual & Task & Rules+Visual & \textbf{Full (Ours)} \\
\midrule
D1 & Overlap & 5/5 & 5/5 & 5/5 & 1/0 & 0/0 & 5/5 & 5/5 \\
D2 & Unsupported objects & 0/0 & 5/5 & 5/5 & 0/0 & 0/0 & 5/5 & 5/5 \\
D3 & Out-of-room placement & 0/0 & 0/0 & 5/5 & 3/2 & 0/0 & 5/5 & 5/5 \\
D4 & Blocked openings & 0/0 & 0/0 & 0/0 & 1/1 & 5/5 & 1/1 & 5/5 \\
D5 & Disconnected routes & 0/0 & 0/0 & 0/0 & 3/3 & 5/5 & 3/3 & 5/5 \\
D6 & Missing required objects & 5/5 & 5/5 & 5/5 & 4/4 & 0/0 & 5/5 & 5/5 \\
D7 & Separated functional pairs & 0/0 & 0/0 & 0/0 & 3/1 & 0/0 & 3/1 & 3/1 \\
D8 & Incorrect orientation & 0/0 & 0/0 & 0/0 & 1/0 & 0/0 & 1/0 & 1/0 \\
D9 & Blocked approaches & 0/0 & 0/0 & 0/0 & 2/2 & 5/5 & 2/2 & 5/5 \\
\midrule
Total & Detect / Locate (FP) & 10/10 (2/10) & 15/15 (2/15) & 20/20 (2/20) & 18/13 (1/45) & 15/15 (0/15) & 30/27 (3/45) & \textbf{39/36 (3/45)} \\
\bottomrule
\end{tabular*}
\par\smallskip
\begin{minipage}{\textwidth}\footnotesize
FP reports false alerts triggered on the paired uncorrupted baseline scenes over the evaluator's supported checks (e.g., 3/45 for Full: 2 from Rules, 1 from Visual, and 0 from Task geometry).
\end{minipage}
\end{table*}

\subsection{Three-Channel Sub-Metric Breakdown}
Table~\ref{tab:app-density} reports the complete sub-metric breakdown across all three channels (four Rule checks, six Visual dimensions, and three Task components) corresponding to Table~\ref{tab:rq1-generation-quality}. On the full 28-prompt benchmark without Skills, AVeG achieves the strongest prompt count satisfaction (82.7), prompt fidelity (70.0), functional-layout dimensions (72.3--79.0), appearance scores (87.4--88.5), and Task components ($N=95.6$, $A=88.5$, $M=39.1$). On the nine held-out long-tail prompts, structured Skills lift every Visual dimension above 94 and raise manipulation readiness $M$ to 55.4.

\begin{table*}[!t]
\caption{Complete three-channel sub-metric breakdown (0--100) across the full 28-prompt benchmark (A) and the 9-prompt held-out long-tail Skill subset (B). Sub-metric abbreviations follow Table~\ref{tab:app-vlm-rubric}.}
\label{tab:app-density}
\centering
\scriptsize
\setlength{\tabcolsep}{3pt}
\renewcommand{\arraystretch}{1.14}
\begin{tabular*}{\textwidth}{@{\extracolsep{\fill}}l cccc cccccc ccc@{}}
\toprule
 & \multicolumn{4}{c}{Rule sub-metrics} & \multicolumn{6}{c}{Visual-semantic dimensions} & \multicolumn{3}{c}{Task geometry} \\
\cmidrule(lr){2-5} \cmidrule(lr){6-11} \cmidrule(lr){12-14}
Method & Coll. & Supp. & Bound. & Count & PF & RF & LC & SR & VP & SC & $N$ & $A$ & $M$ \\
\midrule
\multicolumn{14}{@{}l}{\textit{A. Full 28-prompt benchmark ($n=28$)}} \\
SAGE-B1K & 96.6 & 86.6 & 96.9 & 58.4 & 47.8 & 51.4 & 67.3 & 63.3 & 68.6 & 75.6 & 86.7 & 70.7 & 21.4 \\
SceneSmith-B1K & 95.7 & 91.5 & 100.0 & 67.5 & 36.8 & 55.5 & 62.0 & 58.0 & 80.0 & 67.1 & 93.5 & 85.5 & 24.7 \\
Ours (no Skill) & 97.0 & 83.9 & 100.0 & 82.7 & 70.0 & 79.0 & 78.4 & 72.3 & 87.4 & 88.5 & 95.6 & 88.5 & 39.1 \\
\midrule
\multicolumn{14}{@{}l}{\textit{B. Held-out long-tail Skill subset ($n=9$)}} \\
SAGE-B1K & 95.5 & 83.7 & 98.7 & 43.8 & 45.0 & 48.9 & 63.9 & 58.9 & 67.8 & 70.6 & 91.2 & 71.1 & 25.6 \\
SceneSmith-B1K & 97.8 & 94.9 & 100.0 & 63.1 & 37.2 & 57.8 & 52.2 & 51.1 & 72.8 & 56.7 & 98.6 & 88.9 & 41.0 \\
Ours (no Skill) & 98.2 & 81.1 & 100.0 & 72.8 & 49.6 & 69.4 & 62.9 & 56.4 & 82.7 & 82.6 & 99.8 & 82.3 & 24.8 \\
Ours (Skill-as-prompt) & 98.2 & 77.9 & 99.9 & 75.7 & 50.0 & 65.0 & 56.7 & 56.1 & 83.9 & 81.7 & 86.8 & 94.0 & 34.2 \\
Ours (delayed Skill) & 98.0 & 81.0 & 100.0 & 79.6 & 53.9 & 70.6 & 56.1 & 56.7 & 84.4 & 82.2 & 92.7 & 92.0 & 22.3 \\
Ours (with Skill) & 98.5 & 85.2 & 100.0 & 81.7 & 94.1 & 95.6 & 95.6 & 95.6 & 97.8 & 97.2 & 99.9 & 88.9 & 55.4 \\
\bottomrule
\end{tabular*}
\end{table*}

\subsection{Scene Scale, Generation Runtime, and Compute}
Because AVeG decouples architectural floor-plan and cross-floor structural solving from per-room furnishing, the architecture imposes no hard-coded cap on room or floor counts, with practical scale governed by topological layout constraints and per-room simulation budgets. In our evaluated benchmarks, AVeG without Skills spans 1 to 5 rooms per environment across the 28-prompt RQ2 suite (averaging \textbf{about 2 rooms} and \textbf{over 100 objects} per scene, from compact 31--40 object bedrooms up to 280-object five-room homes and office suites), and scales further to \textbf{seven-room single-story bases} in RQ3 as well as \textbf{furnished two- and three-story buildings} connected by calibrated staircases (Fig.~\ref{fig:multistory-showcase}).

On a single NVIDIA A100 GPU paired with remote LLM/VLM APIs, end-to-end runtime scales roughly linearly with scene complexity and averages approximately \textbf{1 minute per object in the final generated scene}. Wall-clock latency is concentrated in room furnishing and placement (primarily constrained DFS layout search, simulation-in-the-loop physics stability validation, and multi-view rendering within the check-and-repair loop), followed by targeted post-placement object editing, whereas architectural floor-plan generation and planning-agent decision turns remain lightweight. Because multi-room, multi-story, and scene-family pipelines fix architectural geometry before room furnishing or atomic edits, independent rooms, floors, and family variants can be distributed concurrently across workers or GPUs to increase throughput.

\section{Open-Source System Interface and Simulator Compatibility}
\label{app:tools-export}

\subsection{Generation Tools and Supporting Modules}
The planning agent invokes scene construction, editing, multi-story assembly, and scene-family operations through a Model Context Protocol (MCP) server. During execution, eight stage hooks (Table~\ref{tab:stage-hooks}) supply relevant FSP requirements and dispatch actions from enabled Skills. A standalone evaluator assesses saved scenes across all three channels and provides diagnostic evidence for Skill mining. Table~\ref{tab:app-tools} summarizes the core generation tools and supporting modules.

\begin{table}[!htbp]
\caption{Core generation tools and supporting modules in AVeG.}
\label{tab:app-tools}
\centering
\footnotesize
\setlength{\tabcolsep}{3pt}
\renewcommand{\arraystretch}{1.14}
\begin{tabular}{@{}>{\raggedright\arraybackslash}p{0.28\columnwidth} >{\raggedright\arraybackslash}p{0.68\columnwidth}@{}}
\toprule
Component & Core capabilities \\
\midrule
Requirement processing & Compile text, task specifications, and reference observations into an FSP tracking the source of each requirement. \\
Architectural planning & Solve room adjacency, wall-specific connections, and ordering constraints via backtracking; plan openings, PBR finishes, and lighting. \\
Skill dispatch & Select reviewed Skills and dispatch their actions at the relevant construction stages (Table~\ref{tab:stage-hooks}). \\
Object \& group placement & Retrieve indexed assets or synthesize fallback objects via Blender scripts, bind roles, create or extend repeated arrangements, and reserve access space before generic DFS placement. \\
Inspection \& editing & Inspect scene state, check physical stability and visual quality, and revise individual placements with rollback on failed room edits. \\
Multi-story assembly & Align floor layouts, slab openings, and calibrated stairs, and verify connectivity and routes between floors. \\
Task \& scene families & Plan task anchors and functional groups, apply atomic or composed edits, rebind targets and interaction zones, and verify task conditions. \\
Evaluation \& reuse & Evaluate saved scenes across rule, visual, and task channels, identify recurring failures, and assemble candidate Skills for human review. \\
\bottomrule
\end{tabular}
\end{table}

\subsection{Scene Representation and Simulator Compatibility}
Each generation run writes a self-contained structured scene specification recording room polygons, door and window openings, 6-DoF object transforms, semantic roles, support relations, selected ambientCG and Poly Haven PBR finishes, generation traces, and pinned Skill Registry versions, alongside optional simulator-ready USD stages. Because object instances reference indexed BEHAVIOR-1K rigid and articulated assets with calibrated canonical orientation offsets, exported scenes load directly into \textbf{OmniGibson} and \textbf{NVIDIA Isaac Sim / Isaac Lab} for physics simulation, multi-view rendering, and embodied policy evaluation.

\section{Scene-Family Factors, Robot Execution, and Model Details}
\label{app:family-details}

\subsection{Scene-Family Variant Factors}
Across the three structural bases (3, 5, and 7 rooms) in RQ3, both T1 (seat-front navigation) and T2 (tabletop vase retrieval conditions) share nine atomic variation factors: target position, same-category target asset, functional-group layout, target orientation, path obstacle, clutter, wall material, floor material, and lighting, plus one composed multi-factor variant per base. T1 adds two cross-category seat replacements (chair and armchair), yielding 11 atomic + 1 composed variants per base (39 members total). For T2, changing the vase category violates the shared tabletop-vase task specification and is therefore not applicable, yielding 9 atomic + 1 composed variants per base (33 members total). Each candidate variant undergoes automated factor-realization and physical-stability checks to confirm that declared edits take effect without unintended background drift or instability.

\subsection{Simulated Robot Execution Protocol}
In Sec.~\ref{sec:family-difficulty}, all 39 T1 scenes are evaluated across five initial headings (195 trials per action interface) using a simulated 29-joint Unitree G1 humanoid robot controlled by the SONIC whole-body controller (G1/SONIC) and driven by Qwen3.8-Max. Each trial allows up to 2 hours of wall-clock time (reflecting VLM inference and physics stepping) and 320 decision/motion calls. Successful termination requires reaching the seat-front approach region within a $0.45$\,m position tolerance, $30^\circ$ facing tolerance, and $0.25$\,m body clearance.

\subsection{Skill Primitives and Multi-Model Sensitivity Details}
Reviewed Scene Skills combine four cross-domain reusable primitives (role-instance binding, required-group selection program, planner-owned pre-DFS layout, and required-group survival validation) with domain-specific adapters registered to stage hooks (Table~\ref{tab:stage-hooks}). In the four-model visual sensitivity study (Table~\ref{tab:rq2-semantic-validation}B), all four models (Gemini-3.1-Pro-Preview, GPT-5.5, Kimi-K3, and Qwen3.8-Max) evaluate the shared 66-scene cohort under the same compact requirements, four oblique views, and anonymous object inventories, yielding high rank concordance (Kendall's $W=0.845$, mean pairwise Spearman $\rho=0.794$) alongside moderate absolute score agreement ($\text{ICC}(A,1)=0.565$), which motivates backend-specific score calibration.

\section{Representative Failure Cases}
\label{app:limitations}

\noindent\textbf{Reference-conditioned count and object appearance.}
Reference-conditioned scenes preserve the spatial arrangement of repeated groups while occasionally exhibiting minor differences in exact object counts or fine appearance due to catalog availability. For example, in the classroom in Fig.~\ref{fig:reference-showcase}, AVeG reproduces the rows of desks and chairs facing the front of the room, whereas the chairs in the reference photograph have light wooden backs and those in the generated scene have dark backs.

\begin{figure}[!htbp]
    \centering
    \includegraphics[width=\columnwidth,trim=40bp 215bp 40bp 245bp,clip]{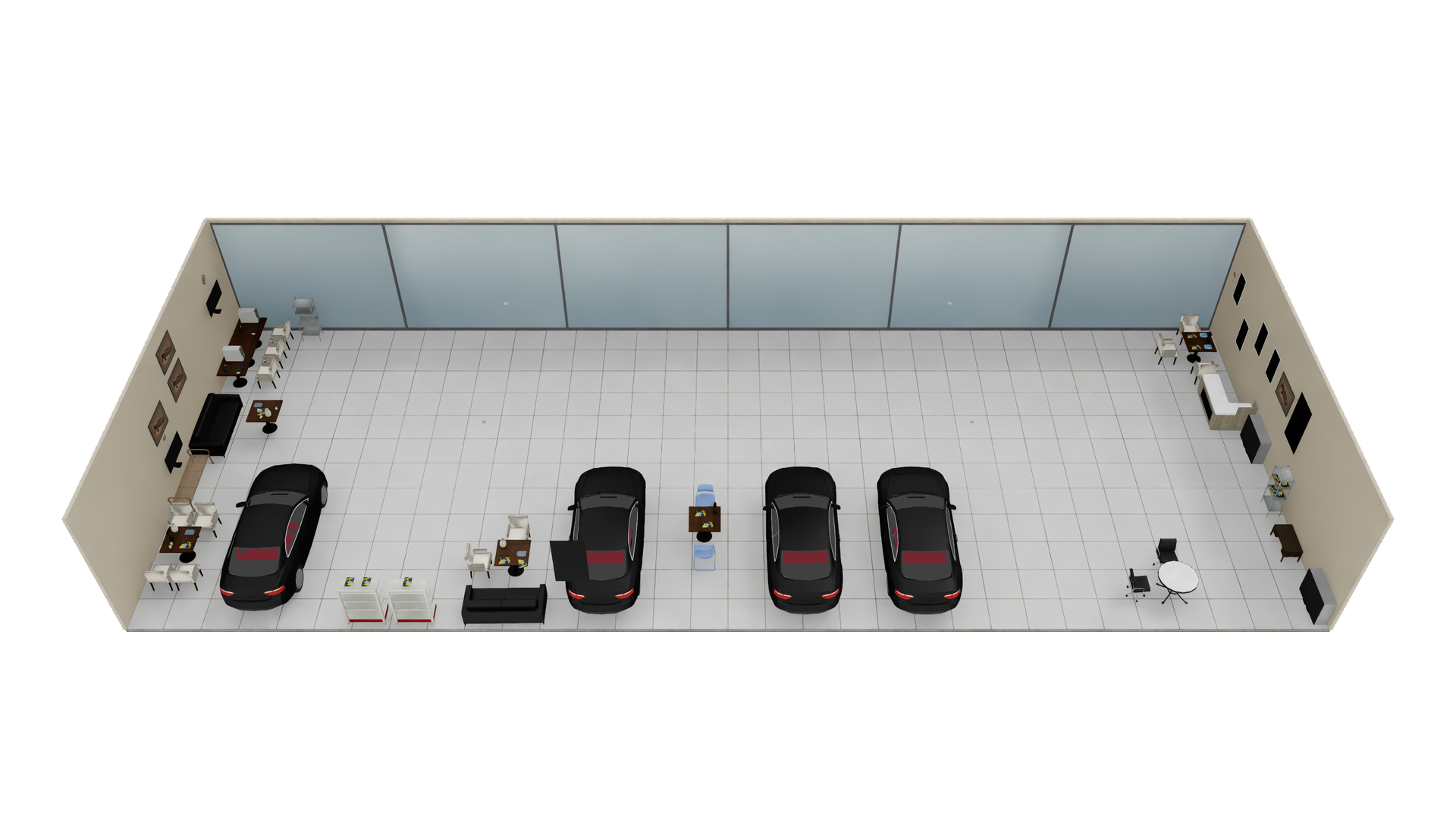}\\[-1pt]
    {\footnotesize (a) Skill-as-prompt}\\[4pt]
    \includegraphics[width=\columnwidth,trim=40bp 215bp 40bp 245bp,clip]{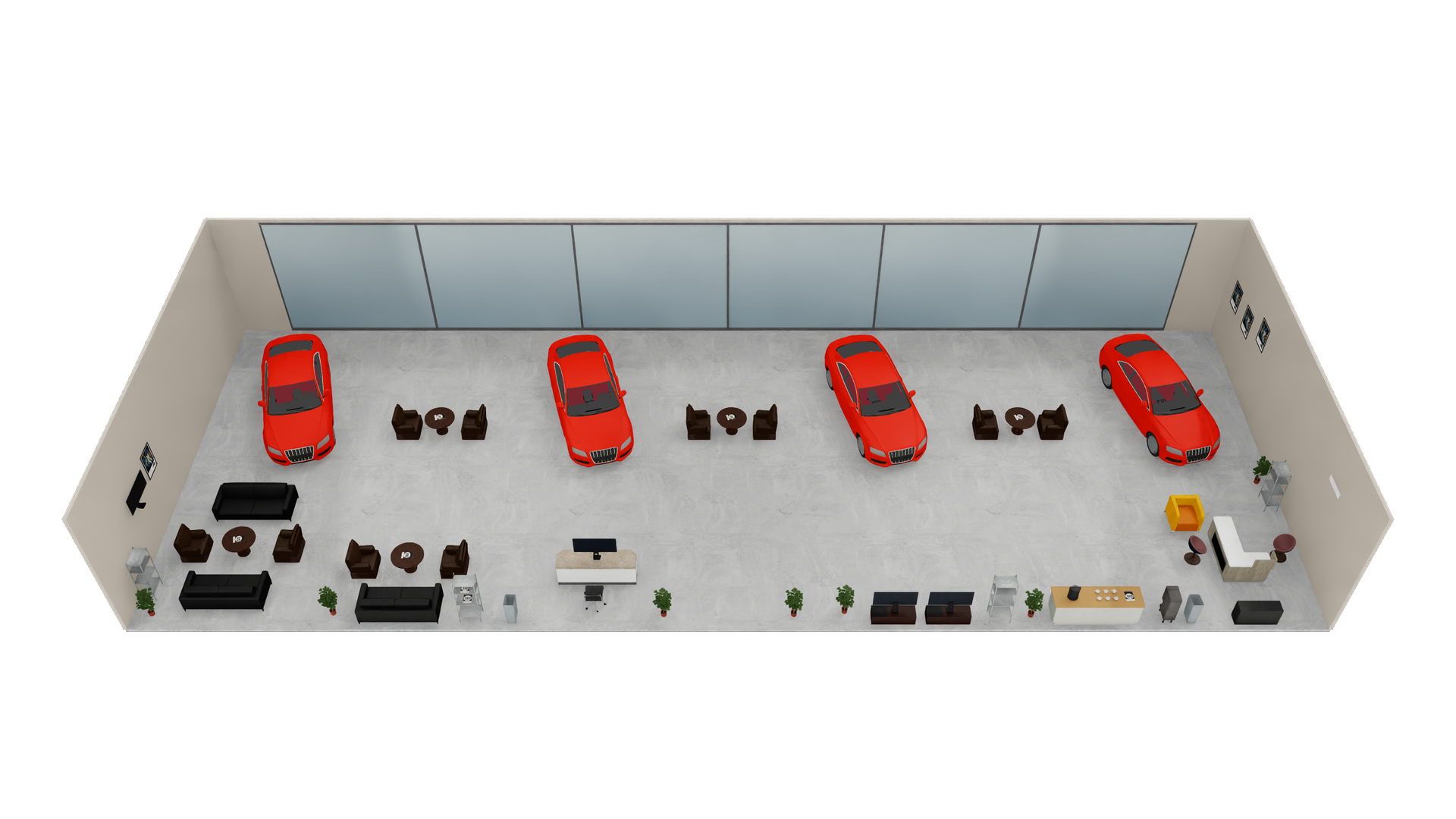}\\[-1pt]
    {\footnotesize (b) Structured Skill}
    \caption{Room-relative placement on an automotive showroom prompt (glass facade along the far wall): (a) Skill-as-prompt places the four cars in a row along the opposite near wall; (b) the structured Skill anchors the vehicle row directly beside the glass facade.}
    \label{fig:showroom-frontage}
\end{figure}

\smallskip
\noindent\textbf{Placement relative to the room.}
The showroom prompt asks for at least four cars in a single row beside the glass facade. Under the Skill-as-prompt condition, AVeG places four cars in a row parallel to the facade, but along the opposite wall (Fig.~\ref{fig:showroom-frontage}(a)), whereas the structured Skill anchors the vehicle row directly along the glazed frontage during pre-DFS zoning (Fig.~\ref{fig:showroom-frontage}(b)). Checking object counts and pairwise row alignment alone would miss this room-relative placement error.

\noindent\textbf{Localizing functional errors.}
All nine localization failures in Table~\ref{tab:app-defects} involve separated functional pairs (D7) or incorrect orientations (D8). The evaluator detects three of five separated pairs and identifies the affected objects in one case. It detects one of five orientation errors and fails to identify the misoriented object.